# Vision-Language Model-Driven Methodology for Bridge Drawing Parsing and Construction Safety Risk Assessment

HAOYANG ZHANG[1*], XIAO PAN[1,2,3*], JIAN GU[1], and BOYONG HUANG[4]

[1] Department of Civil and Environmental Engineering, The Hong Kong University of Science and Technology, Hong Kong, China
[2] HKUST Shenzhen - Hong Kong Collaborative Innovation Research Institute, Shenzhen, China
[3] Guangzhou HKUST Fok Ying Tung Research Institute, Guangzhou, China
[4] Department of Civil and Environmental Engineering, University of California, Berkeley, Berkeley, CA, USA
* *Corresponding authors: hzhanggz@connect.ust.hk; cexiaopan@ust.hk*

## ABSTRACT

Construction safety risk assessment for bridge projects often requires engineers to obtain safety-related information from complex engineering drawings before the assessment can be carried out. In current practice, this information is largely extracted manually, making the process time-consuming and highly dependent on engineering experience. Although recent advances in computer vision and multimodal large language models have created new opportunities for automated engineering drawing interpretation, reliable extraction remains challenging because bridge drawings contain dense annotations, multiple views and tables, and information that must be interpreted across different drawing regions. This study presents an automated framework that combines object detection with multimodal in-context learning (ICL) to extract safety-related indicators from bridge pier drawings. The framework first identifies the drawing regions required for downstream analysis, including elevation views, plan views, and pier parameter tables. Multimodal ICL is then used to guide large language models in extracting pier heights by linking height information in elevation views with the corresponding entries in parameter tables, while pier sectional geometry and symmetry are interpreted from plan views. Experiments on real-world bridge engineering drawings demonstrate the effectiveness of the proposed approach. The best detector achieved a mean average precision (mAP50–95) of 0.9544, while multimodal ICL achieved 82.25% accuracy for pier-height extraction and 80.50% joint accuracy for sectional assessment, requiring correct shape, count, and symmetry predictions. Overall, the proposed framework reduces the need for manual drawing interpretation and provides reliable structured information to support automated bridge construction safety assessment.

## 1 INTRODUCTION

Bridge construction safety risk assessment relies on accurate information extracted from bridge drawings and evaluated against relevant engineering guidelines. For example, JT/T 1375.2-2025 specifies nine indicators for assessing collapse likelihood during pier concrete pouring, including drawing-derived pier height and sectional shape and seven additional project-related indicators (JT/T 1375.2 2025). However, extracting these indicators requires engineers to interpret information distributed across elevation views, plan views, and parameter tables, making manual assessment time-consuming and labor-intensive.

In recent years, computer vision technologies have shown strong potential for automating various civil engineering applications, such as structural damage detection (Pan et al. 2025a, Pan and Yang 2025, Chen et al. 2026, Zhang et al. 2026), construction monitoring (Pan et al. 2025b, Xiao et al. 2025, Xiao et al. 2026), scan-to-modelling (Xie et al. 2024; Xie et al. 2027), and engineering drawing parsing (Elyan et al.

2020, Jamieson et al. 2024, Faltin et al. 2024). More recently, multimodal large language models, particularly vision-language models (VLMs), have been shown to offer new opportunities for visual-semantic understanding. However, accurately interpreting dense annotations and relationships across drawing regions remains challenging (Hou et al. 2025, Picard et al. 2025). To further enhance the performance of VLMs, multimodal ICL provides a promising approach by guiding model interpretation through visual-text demonstrations without additional training (Alayrac et al. 2022, Li et al. 2024).

To this end, this study proposes a modular VLM-driven framework combining object detection and multimodal ICL for extracting structured information from bridge drawings. Its applicability is demonstrated through pier-height extraction across elevation views and parameter tables, together with sectional-shape and symmetry interpretation from plan views. The main contributions are: (1) conducting a pilot study on a bridge drawing parsing framework integrating region localization and structured risk-related indicator extraction; and (2) conducting a systematic evaluation of multimodal ICL for cross-region information association and geometric interpretation across four prevalent VLMs. The resulting indicators provide structured inputs for subsequent guideline-based construction safety risk assessment.

# 2 METHODOLOGY

## 2.1 Overall Framework

Fig. 1 presents a two-module framework for structured indicator extraction from bridge drawings. Module 1 localizes and semantically labels task-relevant regions of interest (ROIs), while Module 2 applies multimodal ICL to extract indicators. This modular design can accommodate different bridge drawings and engineering tasks.

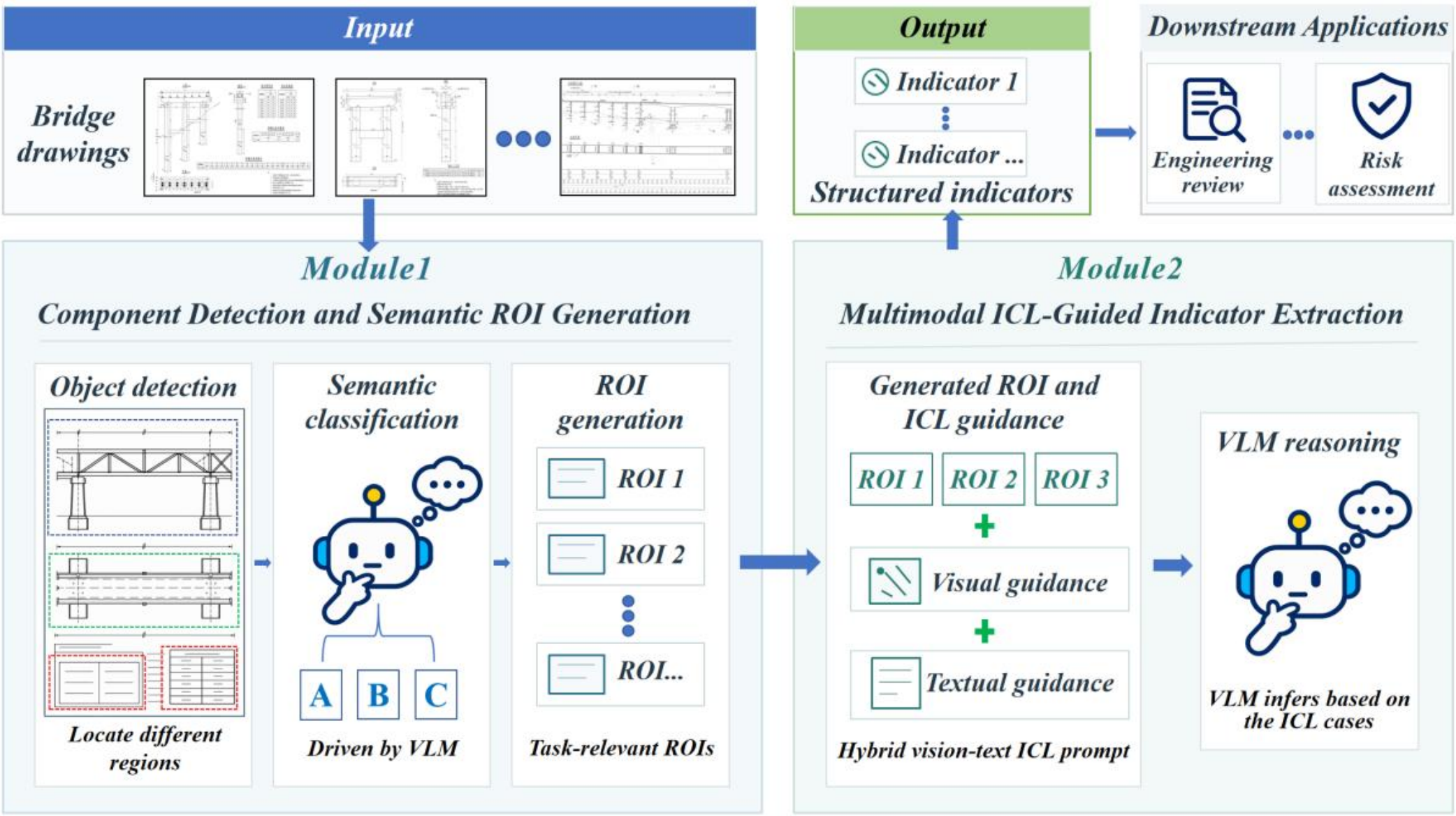

Fig. 1. Overall framework of the proposed pipeline.

**Module 1: Component Detection and Semantic ROI Generation.** An object detector identifies drawing components (views, tables, and notes). A VLM assigns engineering meanings to detected regions, which are then selected and cropped as labeled ROIs for the target task.

**Module 2: Multimodal ICL-Guided Indicator Extraction.** Visual-text demonstrations guide a VLM to associate evidence across ROIs and extract structured indicators. To ensure a fair comparison, the same ICL demonstration shown in Fig. 3 was used for each corresponding extraction task across all four VLMs, with all demonstrations excluded from the evaluation sets.

## 2.2 Bridge-Pier Indicator Extraction Task

Bridge-pier general construction drawings serve as the evaluation case. Fig. 2 illustrates the indicators to be extracted, while Fig. 3 presents the corresponding multimodal ICL demonstrations. Module 1 selects elevation, plan, and pier-parameter-table ROIs. Module 2 matches elevation symbols to tabulated heights and identifies sectional shape, pier count, and symmetry in plan views. The outputs support guideline-based safety assessment.

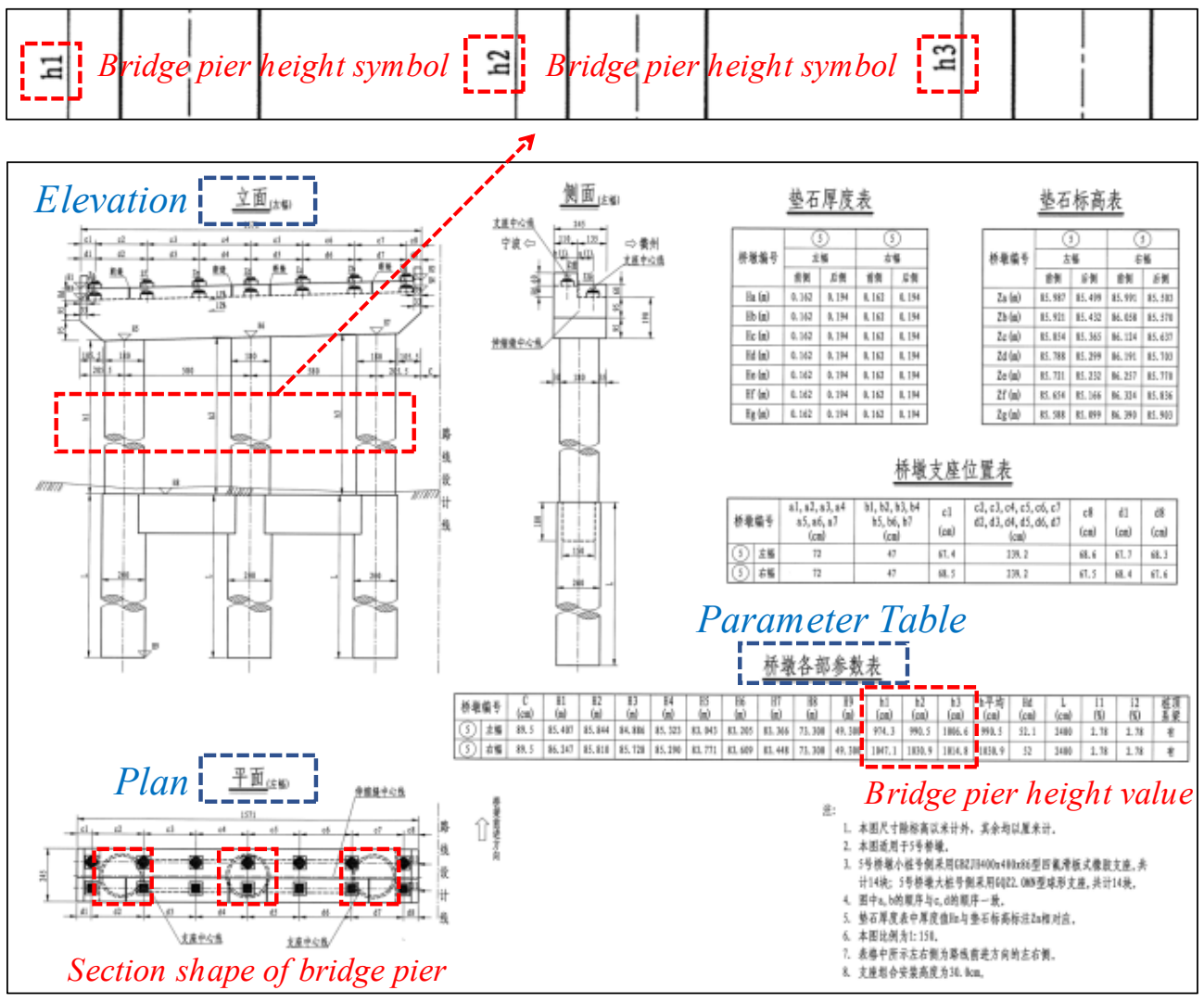

垫石厚度表

| 桥墩编号 | ⑤ | | ⑤ | |
| --- | --- | --- | --- | --- |
| | 左幅 | | 右幅 | |
| | 前侧 | 后侧 | 前侧 | 后侧 |
| Ha(m) | 0.162 | 0.194 | 0.162 | 0.194 |
| Hb(m) | 0.162 | 0.194 | 0.162 | 0.194 |
| Hc(m) | 0.162 | 0.194 | 0.162 | 0.194 |
| Hd(m) | 0.162 | 0.194 | 0.162 | 0.194 |
| He(m) | 0.162 | 0.194 | 0.162 | 0.194 |
| Hf(m) | 0.162 | 0.194 | 0.162 | 0.194 |
| Hg(m) | 0.162 | 0.194 | 0.162 | 0.194 |

垫石标高表

| 桥墩编号 | ⑤ | | ⑤ | |
| --- | --- | --- | --- | --- |
| | 左幅 | | 右幅 | |
| | 前侧 | 后侧 | 前侧 | 后侧 |
| Za(m) | 85.987 | 85.499 | 85.991 | 85.503 |
| Zb(m) | 85.921 | 85.432 | 86.058 | 85.570 |
| Zc(m) | 85.854 | 85.365 | 86.124 | 85.637 |
| Zd(m) | 85.788 | 85.299 | 86.191 | 85.703 |
| Ze(m) | 85.721 | 85.232 | 86.257 | 85.770 |
| Zf(m) | 85.654 | 85.166 | 86.324 | 85.836 |
| Zg(m) | 85.588 | 85.099 | 86.390 | 85.903 |

桥墩支座位置表

| 桥墩编号 | | a1,a2,a3,a4 a5,a6,a7 (cm) | b1,b2,b3,b4 b5,b6,b7 (cm) | c1 (cm) | c2,c3,c4,c5,c6,c7 d2,d3,d4,d5,d6,d7 (cm) | c8 (cm) | d1 (cm) | d8 (cm) |
| --- | --- | --- | --- | --- | --- | --- | --- | --- |
| ⑤ | 左幅 | 72 | 47 | 67.4 | 239.2 | 68.6 | 67.7 | 68.3 |
| ⑤ | 右幅 | 72 | 47 | 68.5 | 239.2 | 67.5 | 68.4 | 67.6 |

桥墩各部参数表

| 桥墩编号 | | C (cm) | H1 (m) | H2 (m) | H3 (m) | H4 (m) | H5 (m) | H6 (m) | H7 (m) | H8 (m) | H9 (m) | h1 (cm) | h2 (cm) | h3 (cm) | h平均 (cm) | Hd (cm) | L (cm) | i1 (%) | i2 (%) | 桩顶系梁 |
| --- | --- | --- | --- | --- | --- | --- | --- | --- | --- | --- | --- | --- | --- | --- | --- | --- | --- | --- | --- | --- |
| ⑤ | 左幅 | 89.5 | 85.407 | 85.844 | 84.886 | 85.323 | 83.043 | 83.205 | 83.366 | 73.300 | 49.300 | 974.3 | 990.5 | 1006.6 | 990.5 | 52.1 | 2400 | 2.78 | 2.78 | 有 |
| ⑤ | 右幅 | 89.5 | 86.247 | 85.810 | 85.728 | 85.290 | 83.771 | 83.609 | 83.448 | 73.300 | 49.300 | 1047.1 | 1030.9 | 1014.8 | 1030.9 | 52 | 2400 | 2.78 | 2.78 | 有 |

Fig. 2. Bridge-pier drawing demonstration showing elevation, parameter-table, and plan-view evidence required for indicator extraction.

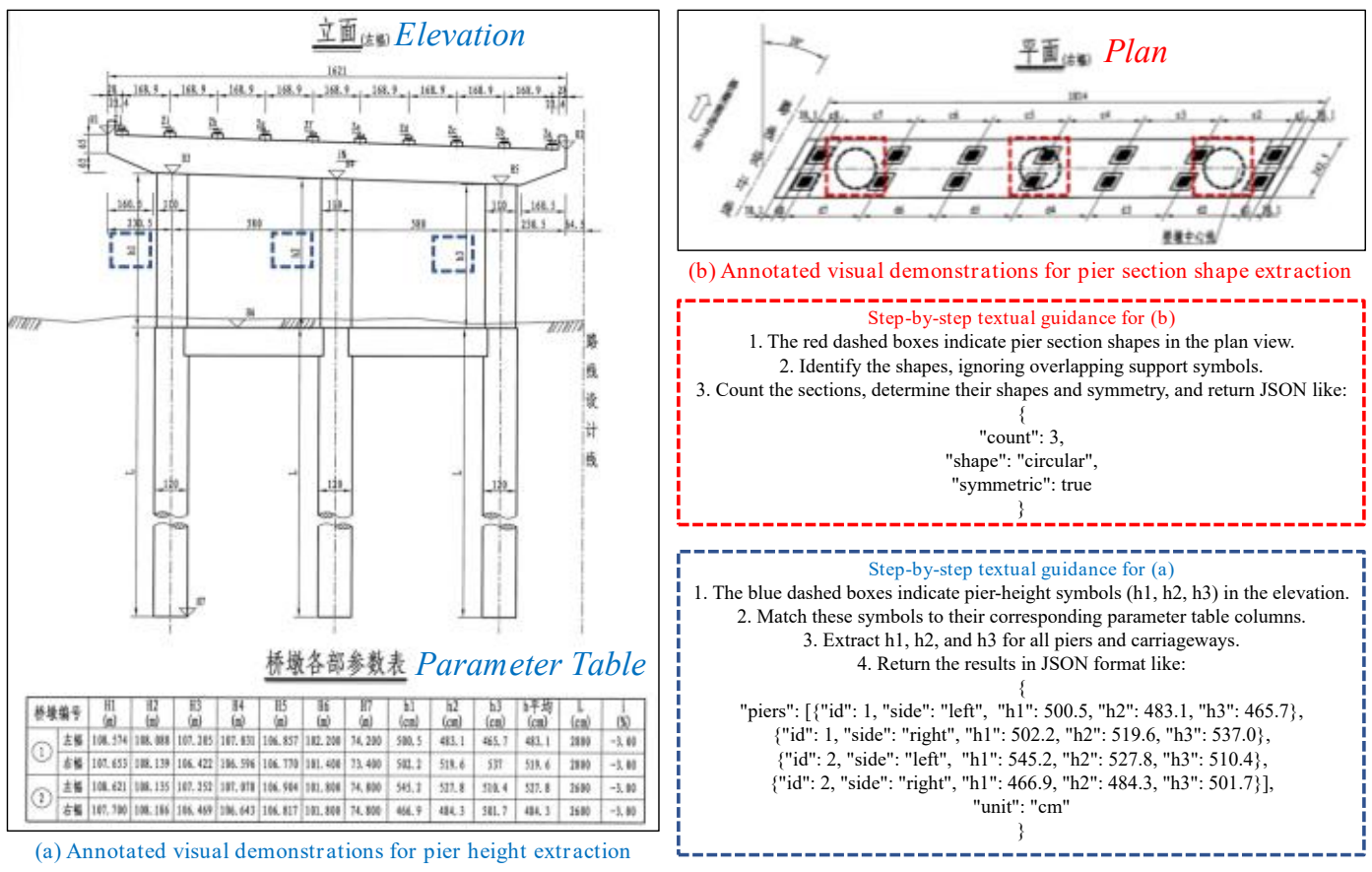

桥墩各部参数表 *Parameter Table*

| 桥墩编号 | | H1 (m) | H2 (m) | H3 (m) | H4 (m) | H5 (m) | H6 (m) | H7 (m) | h1 (cm) | h2 (cm) | h3 (cm) | h平均 (cm) | L (cm) | i (%) |
| --- | --- | --- | --- | --- | --- | --- | --- | --- | --- | --- | --- | --- | --- | --- |
| ① | 左幅 | 108.574 | 108.088 | 107.205 | 107.031 | 106.857 | 102.200 | 74.200 | 500.5 | 483.1 | 465.7 | 483.1 | 2800 | -3.00 |
| | 右幅 | 107.653 | 108.139 | 106.422 | 106.596 | 106.770 | 101.400 | 73.400 | 502.2 | 519.6 | 537 | 519.6 | 2800 | -3.00 |
| ② | 左幅 | 108.621 | 108.135 | 107.252 | 107.078 | 106.904 | 101.800 | 74.800 | 545.2 | 527.8 | 510.4 | 527.8 | 2600 | -3.00 |
| | 右幅 | 107.700 | 108.186 | 106.469 | 106.643 | 106.817 | 101.800 | 74.800 | 466.9 | 484.3 | 501.7 | 484.3 | 2600 | -3.00 |

(a) Annotated visual demonstrations for pier height extraction

Fig. 3. Annotated ROI examples and textual guidance for multimodal ICL prompting.

# 3 EXPERIMENTAL STUDIES

## 3.1 Evaluation of Module 1: Component Detection and Semantic ROI Generation

Experiments used an NVIDIA RTX 5090 GPU (32 GB) for detector training and inference; Qwen3-VL and Gemini were accessed through Alibaba Cloud Bailian and Google official APIs, respectively. Module 1 used 555 labeled drawings (444 training, 111 validation). RT-DETR-L, RT-DETR-X, and YOLO26s were trained for 200 epochs at 960 pixels with AdamW (learning rate 0.001), cosine scheduling, and batches of 2, 1, and 8 (Zhao et al. 2024, Jocher et al. 2026). RT-DETR-L achieved the best validation mAP50–95 (0.9544; Table 1), whereas YOLO26s reached 104.63 frames per second (FPS; Table 2).

Table 1. Validation performance of the object detectors.

| Model | Precision | Recall | F1 | mAP50 | mAP75 | mAP50-95 |
| --- | --- | --- | --- | --- | --- | --- |
| RT-DETR-L | 0.9928 | 0.9949 | 0.9939 | 0.9945 | 0.9945 | 0.9544 |
| RT-DETR-X | 0.9927 | 0.9970 | 0.9948 | 0.9927 | 0.9927 | 0.9505 |
| YOLO26s | 0.9931 | 0.9961 | 0.9946 | 0.9946 | 0.9946 | 0.9381 |

Table 2. Detector complexity (GFLOPs: billion floating-point operations) and inference efficiency.

| Model | Parameters (M) | GFLOPs | Latency (ms/image) | FPS |
| --- | --- | --- | --- | --- |
| RT-DETR-L | 32.81 | 238.71 | 24.95 | 40.08 |
| RT-DETR-X | 67.31 | 518.48 | 33.03 | 30.27 |
| YOLO26s | 9.95 | 50.64 | 9.56 | 104.63 |

Training and validation losses stabilized after an initial decline (Fig. 4). Fig. 5 shows component localization on two representative bridge-pier drawings.

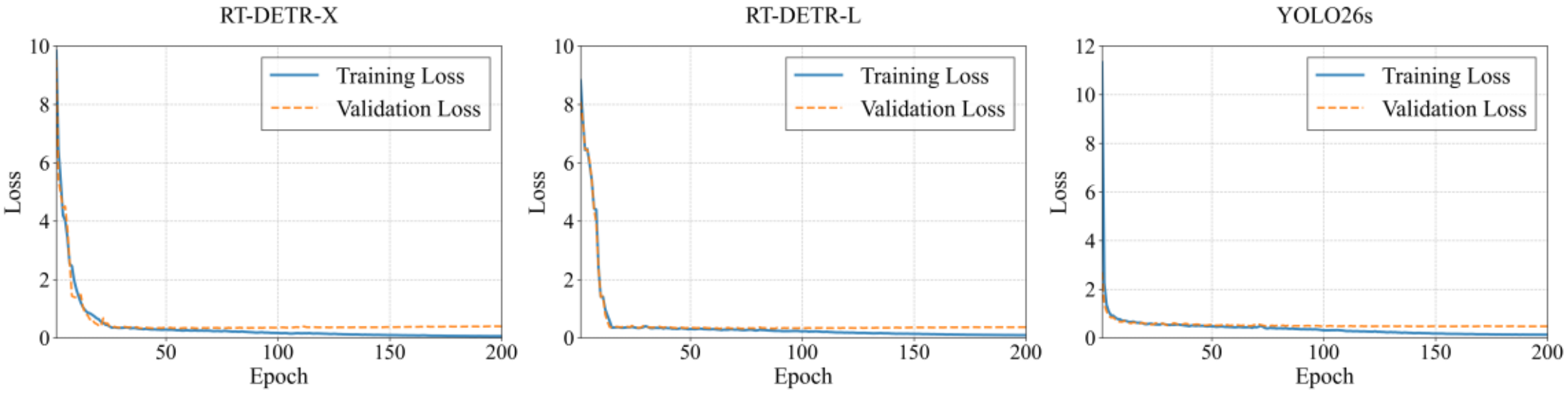

Fig. 4. Training and validation loss curves of the three object detectors.

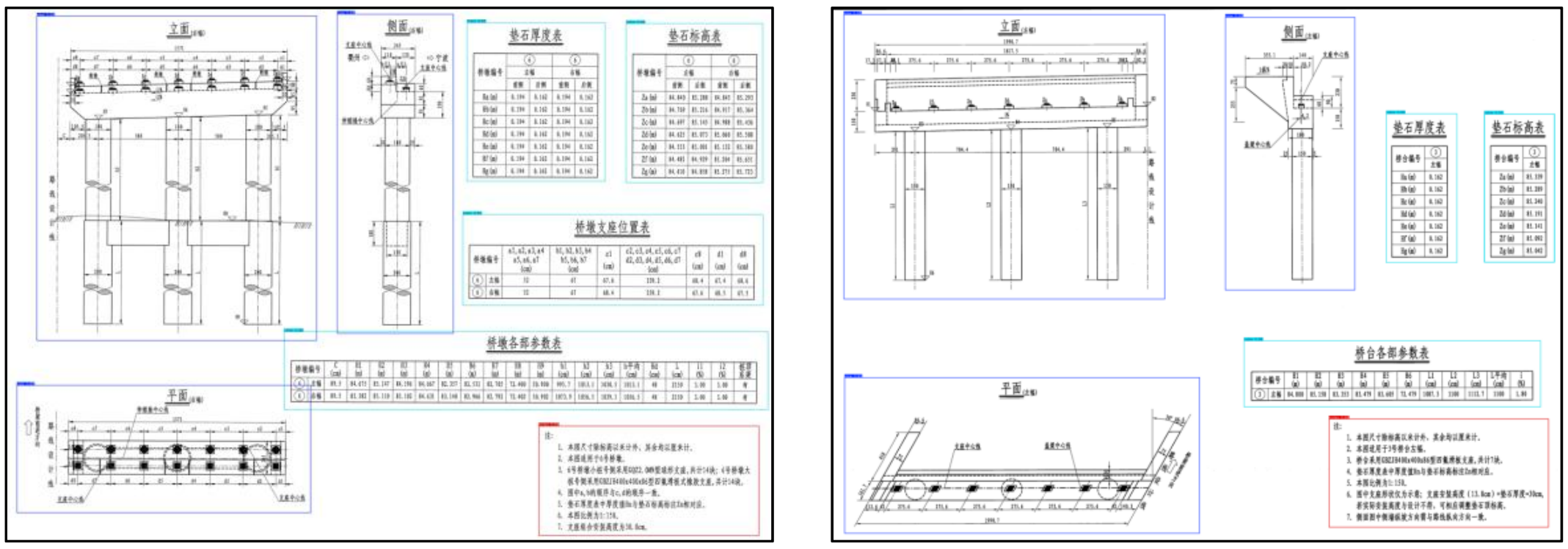

Fig. 5. Representative detection results on two bridge pier general construction drawings.

Four VLMs were evaluated on ground-truth view and table regions from all 555 drawings: Qwen3-VL-8B-Instruct (M1), Qwen3-VL-32B-Instruct (M2), Gemini-2.5-Flash-Lite (M3), and Gemini-2.5-Flash (M4) (Bai et al. 2025, Gemini Team 2025). View and table accuracy were each calculated per drawing; all relevant regions of a given type had to be classified correctly. All four VLMs reached 100% for both tasks (Table 3).

Table 3. VLM-based semantic classification of view and table regions.

| Model | View acc. (%) | View time (s) | Table acc. (%) | Table time (s) |
| --- | --- | --- | --- | --- |
| M1 | 100.00 | 0.901 | 100.00 | 0.798 |
| M2 | 100.00 | 1.325 | 100.00 | 0.961 |
| M3 | 100.00 | 2.656 | 100.00 | 3.351 |
| M4 | 100.00 | 3.581 | 100.00 | 4.123 |

## 3.2 Evaluation of Module 2: Multimodal ICL-Enhanced Indicator Extraction

Module 2 was evaluated using 400 RT-DETR-L-generated elevation–table ROI pairs manually screened for complete task-relevant content, rather than ground-truth crops. Symbol and height accuracies were calculated per ROI pair, requiring all target symbols or height values, respectively, to be correctly extracted. Height values had to exactly match the ground-truth numerical values, with no tolerance. ICL improved height accuracy from 18.75%–50.75% to 60.75%–82.25%; M4 reached 82.25%, with average response time increasing from 13.83 to 15.12 s (Table 4).

Table 4. Pier-height extraction without and with ICL.

| Model | Setting | Symbol acc. (%) | Height acc. (%) | Avg. time (s) |
| --- | --- | --- | --- | --- |
| M1 | Without ICL | 20.25 | 18.75 | 3.88 |

| Model | Setting | Symbol acc. (%) | Height acc. (%) | Avg. time (s) |
| --- | --- | --- | --- | --- |
| | With ICL | 65.25 | 60.75 | 4.28 |
| M2 | Without ICL | 34.25 | 34.25 | 5.93 |
| | With ICL | 72.25 | 72.25 | 6.29 |
| M3 | Without ICL | 24.50 | 24.50 | 6.78 |
| | With ICL | 62.25 | 62.25 | 7.09 |
| M4 | Without ICL | 50.75 | 50.75 | 13.83 |
| | With ICL | 82.25 | 82.25 | 15.12 |

The 400 similarly screened plan-view ROIs were evaluated individually and comprised 100 each of circular, rectangular, square, and parallelogram sections (300 symmetric; 100 asymmetric). Section configuration accuracy required both shape and count to be correct; joint accuracy additionally required correct symmetry. With ICL, M4 obtained 81.50% section configuration accuracy, 98.25% symmetry accuracy, and 80.50% joint accuracy (Table 5).

Table 5. Section configuration and symmetry assessment without and with ICL.

| Model | Setting | Section configuration acc. (%) | Symmetry acc. (%) | Joint acc. (%) | Avg. time (s) |
| --- | --- | --- | --- | --- | --- |
| M1 | Without ICL | 16.75 | 64.75 | 12.75 | 0.97 |
| | With ICL | 57.25 | 96.25 | 55.75 | 1.48 |
| M2 | Without ICL | 30.00 | 77.25 | 25.25 | 1.53 |
| | With ICL | 69.75 | 96.50 | 68.50 | 1.75 |
| M3 | Without ICL | 33.00 | 51.50 | 27.75 | 2.87 |
| | With ICL | 68.25 | 97.75 | 67.00 | 3.59 |
| M4 | Without ICL | 45.50 | 67.25 | 43.75 | 3.47 |
| | With ICL | 81.50 | 98.25 | 80.50 | 4.54 |

# 4 CONCLUSIONS

This study proposed a two-module methodology combining object detection, semantic ROI generation, and multimodal ICL for safety-related bridge drawing parsing. RT-DETR-L achieved 0.9544 validation mAP50–95. With ICL, the highest height, section configuration, and joint accuracies were 82.25%, 81.50%, and 80.50%, respectively; joint correctness required shape, count, and symmetry. Evaluation was limited to bridge-pier drawings and selected indicators, so performance on other drawings, geometries, and annotations remains unverified. Detection errors may propagate downstream, ICL depends on demonstration selection, and cloud-based VLMs face efficiency and deployment constraints. Engineering verification remains necessary for safety-critical use. Future work will expand real-world evaluation, improve uncertainty-aware cross-region evidence checking, develop compact VLMs for local deployment, and integrate guideline-based risk assessment.